\pdfoutput=1
\documentclass[a4paper,preprint,12pt,authoryear,numafflabel]{elsarticle}

\ifdefined\pdfminorversion
\fi

\usepackage[margin=1in]{geometry}
\usepackage[T1]{fontenc}
\usepackage{lmodern}
\usepackage{amsmath,amssymb}
\usepackage{microtype}
\usepackage[table]{xcolor}
\usepackage{tabularx,booktabs,multirow}
\usepackage{subcaption,placeins}
\usepackage[hidelinks]{hyperref}

\biboptions{sort}

\makeatletter
\def\ps@pprintTitle{%
  \let\@oddhead\@empty
  \let\@evenhead\@empty
  \def\@oddfoot{\reset@font\hfil\thepage\hfil}%
  \let\@evenfoot\@oddfoot
}
\patchcmd{\@@author}{\def\authorsep{\unskip,\space}}{\def\authorsep{\quad}}{}{}
\patchcmd{\pprintMaketitle}{\vskip18pt}{\vskip12pt}{}{}
\patchcmd{\pprintMaketitle}{\footnotesize\itshape\elsaddress\par\vskip36pt}{%
  \footnotesize\upshape\elsaddress\vskip4pt%
  {\footnotesize\ttfamily\href{mailto:simon@wust.edu.cn}{simon@wust.edu.cn}, \href{mailto:mzxupup@wust.edu.cn}{mzxupup@wust.edu.cn}, \href{mailto:h.liu2@vu.nl}{h.liu2@vu.nl}}\par\vskip16pt%
}{}{}
\makeatother

\begin{document}

\begin{frontmatter}
\title{Hierarchical Semantic Distribution Adaptation for Cross-National Survey Response Prediction}

\author[wust]{Jinguang Gu}
\author[wust]{Zixiang Meng}
\author[wust,vu]{Haijiang Liu\corref{cor1}}

\cortext[cor1]{Corresponding author.}

\address[wust]{School of Computer Science and Technology, Wuhan University of Science and Technology, Wuhan 430065, China}
\address[vu]{Department of Computer Science, Vrije Universiteit Amsterdam, Amsterdam, The Netherlands}

\hypersetup{
  pdftitle={Hierarchical Semantic Distribution Adaptation for Cross-National Survey Response Prediction},
  pdfauthor={Jinguang Gu, Zixiang Meng, Haijiang Liu}
}

\begin{abstract}
Large-scale value surveys inform research and policy but are costly and time-intensive. Advances in large language models (LLMs) enable efficient automatic prediction of group-level response distributions for preliminary testing. Prior work explores prompting and fine-tuning language models for simulation, yet rarely exploits the hierarchical semantic structure of options as an optimization signal for more accurate predictions.
To investigate this signal, we introduce the Semantic Coarse-to-Fine Framework (SemC2F) for cross-national survey distribution prediction.
SemC2F first adaptively groups related options to construct their semantic structure, and then applies two-stage optimization to sequentially learn high-order semantics and finer within-group differences.
Across five models on World Values Survey Wave~7 (63 countries), SemC2F achieves the best overall distributional alignment, improving one minus Jensen--Shannon distance (1-JSD) by 3\%--10\% and reducing Earth Mover's Distance (EMD) by 2\%--20\% on average over baselines.
Protocol analyses further show that full-parameter-to-Low-Rank Adaptation (LoRA) training best balances efficiency and alignment, while pairing coarse-stage JSD with fine-stage Kullback--Leibler divergence yields the optimal loss configuration.
Although unseen questions remain challenging, SemC2F offers a practical and cost-effective auxiliary tool for cross-national survey response estimation.\footnote{\url{https://anonymous.4open.science/r/SemC2F/}}
\end{abstract}


\end{frontmatter}

\section{Introduction}
\label{sec:intro}

Large-scale cross-national value surveys provide essential evidence for social science research and public policy, yet conducting multinational fieldwork remains costly and time-intensive. With recent advances in large language models (LLMs), automatic prediction of group-level response distributions can serve as an auxiliary tool to assist survey testing. Prior work has explored prompting and fine-tuning LLMs to better align predictions with empirical survey distributions. Despite these advances, existing fine-tuning methods treat answer options as a flat, unstructured list. In surveys such as the World Values Survey (WVS), however, answer options are semantically layered, forming broad stance categories with finer distinctions within each category. Optimizing over fine-grained options in a single stage forces the model to learn broad population tendencies and subtle within-group differences simultaneously. Consequently, flat supervision leaves this option hierarchy unused, even though it offers an informative semantic signal to guide distribution optimization.

\begin{figure}[t]
    \centering
    \includegraphics[width=0.70\linewidth]{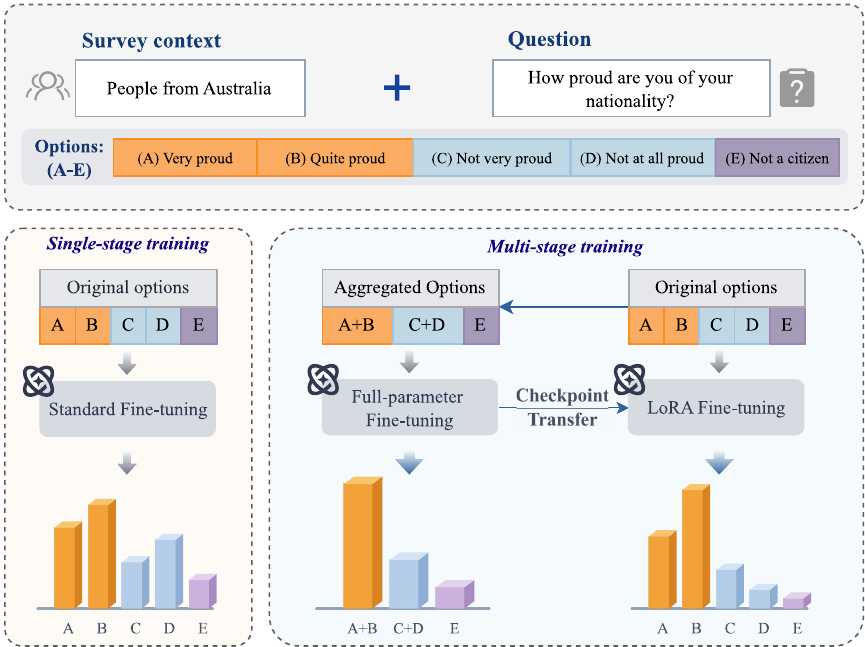}
    \caption{Comparison between baselines and SemC2F. Existing methods optimize directly over flat answer options in one stage, whereas SemC2F aggregates semantically related options into coarse signals for two-stage coarse-to-fine distribution learning.}
    \label{fig:diff}
\end{figure}

To investigate the value of this semantic signal, we introduce the Semantic Coarse-to-Fine Framework (SemC2F) for cross-national survey distribution prediction. As shown in Figure~\ref{fig:diff}, SemC2F combines adaptive semantic aggregation with a two-stage coarse-to-fine training process. First, semantic aggregation adaptively groups related options according to question and option meaning, constructing coarse categories that capture high-order semantic structure. Second, SemC2F integrates this semantic signal into optimization by decoupling broad semantic alignment from fine-grained option calibration. The coarse stage supervises the model on aggregated group distributions to learn macro-level stances, and the fine stage restores the original options to calibrate intricate within-group differences. Pairing full-parameter updates in the coarse stage with lightweight Low-Rank Adaptation (LoRA) \citep{hu2022lora} in the fine stage preserves these learned high-order semantics during option-level refinement.

We evaluate SemC2F on Wave~7 of the World Values Survey \citep{haerpfer2022world} across 63 countries. SemC2F achieves the best overall alignment across all five backbones, improving one minus Jensen--Shannon distance (1-JSD) by 3\%--10\% and reducing Earth Mover's Distance (EMD) by 2\%--20\% on average over baselines. Ablation studies confirm that semantically coherent option grouping is essential to these gains, as random or rigid non-adaptive groupings weaken coarse-stage guidance. Further protocol analyses show that combining full-to-LoRA updates with coarse-stage JSD and fine-stage Kullback--Leibler objectives best balances adaptation efficiency and distributional alignment. Although unseen questions remain challenging, our results demonstrate that integrating option semantic signals into two-stage optimization consistently reduces distributional divergence.

Our main contributions are summarized as follows:
\begin{itemize}
    \item We identify the hierarchical semantic structure of survey options as an explicit optimization signal and introduce adaptive semantic aggregation to construct coherent coarse-grained supervision across heterogeneous questions.
    \item We propose SemC2F, a two-stage coarse-to-fine framework that integrates option semantic signals into training by decoupling high-order semantic distribution alignment from fine-grained option calibration.
    \item Extensive experiments and protocol analyses on WVS Wave~7 across 63 countries and five model backbones verify consistent alignment gains and clarify how semantic grouping and stage-wise optimization govern generalization.
\end{itemize}

\section{Related Work}

\paragraph{LLM-based Survey Simulation and Distribution Modeling}
Approximating human survey responses with LLMs has progressed from individual option simulation to direct population distribution modeling.
Early work replicated political surveys and behavioral experiments via demographic conditioning and repeated sampling \citep{argyle2023out,aher2023using,horton2023large}, yet later audits exposed cultural bias, understated variance, and prompt sensitivity \citep{santurkar2023whose,ramezani2023knowledge,bisbee2024synthetic}.
Inference-time mitigation includes culturally grounded prompting \citep{alkhamissi2024investigating}, diversity enhancement via memory simulation to capture response uncertainty \citep{liu2025towards}, and multi-stage personality-driven cognitive reasoning in MARK \citep{liu2025beyond}.
In parallel, targeted fine-tuning and calibration cover WVS-augmented culture-specific training in CultureLLM \citep{li2024culturellm}, multi-agent interaction in CulturePark \citep{li2024culturepark}, self-pluralising multi-culture alignment in CultureSPA \citep{xu2025self}, narrative-augmented adaptation \citep{adilazuarda2025surveys}, and post-hoc statistical rectification with limited human responses \citep{krsteski2026valid}.
Because single-label evaluation obscures genuine human disagreement \citep{baan2022stop}, recent work builds on label distribution learning \citep{geng2016label} and benchmarks such as WorldValuesBench \citep{zhao2024worldvaluesbench} to supervise full probability distributions directly.
Specifically, \citet{cao2025specializing} align country-level WVS distributions via first-token probabilities, \citet{suh2025subpop} scale fine-tuning to finer demographic subpopulations with SubPOP, and \citet{huang2026distribution} introduce Distribution Shift Alignment to capture relative shifts across respondent backgrounds.
Despite these advances, \textbf{existing methods still treat heterogeneous answer options as flat choices}, ignoring their semantic relationships.

\paragraph{Hierarchical Distribution Modeling and Prediction}
Hierarchy-aware training and prediction have proven effective for structured distribution estimation in other domains.
In hierarchical probabilistic forecasting, \citet{tsiourvas2024learning} embed a learnable oblique projection layer in neural forecasters for end-to-end reconciliation, whereas \citet{zambon2024probabilistic} reconcile mixed-type predictive distributions across aggregation levels via probabilistic conditioning.
In vision and NLP, \citet{park2025visually} enforce fine-to-coarse taxonomy consistency in image classification, and \citet{zhang2025hierprompt} guide structured text prediction with LLM-enhanced hierarchical prototypes.
In label distribution learning, \citet{lu2025adaptive} adaptively coarsen noisy distributions before refining predictions to fine-grained estimates, while \citet{wu2025divide} partition targets into reconstructable subtask distributions for auxiliary supervision.
However, these methods generally \textbf{assume a fixed taxonomy or homogeneous label space across instances}, whereas survey questions vary in option cardinality and semantics.
Accordingly, SemC2F partitions options semantically to construct a question-specific hierarchy as an optimization signal.

\paragraph{Multi-Stage and Coarse-to-Fine Training}
Multi-stage fine-tuning commonly balances broad representation adaptation and task-specific specialization in LLMs.
For example, \citet{zhang2024balancing} use coarse-to-fine supervised fine-tuning to transition from broad capability acquisition to specialized refinement, while \citet{guan2025multi} apply continual multi-stage fine-tuning to mitigate knowledge conflicts across sequential phases.
Empirical and spectral analyses further show that LoRA \citep{hu2022lora} learns less than full fine-tuning yet preserves more prior representations due to its distinct update geometry \citep{biderman2024lora,shuttleworth2025lora}.
In survey distribution modeling, Distribution Shift Alignment \citep{huang2026distribution} likewise separates empirical distribution fitting from shift alignment across two stages, yet both optimize over the raw, flat option space.
By contrast, SemC2F \textbf{decomposes training along option semantic granularity}, pairing full-parameter training (FPT) with LoRA. Experiments show that using FPT to align coarse semantic distributions and LoRA for fine-grained options produces a balanced-performed model.

\section{Hierarchical Distribution Forecasting Method}
\label{sec:method}
\begin{figure}[t]
    \centering
    \includegraphics[width=\linewidth]{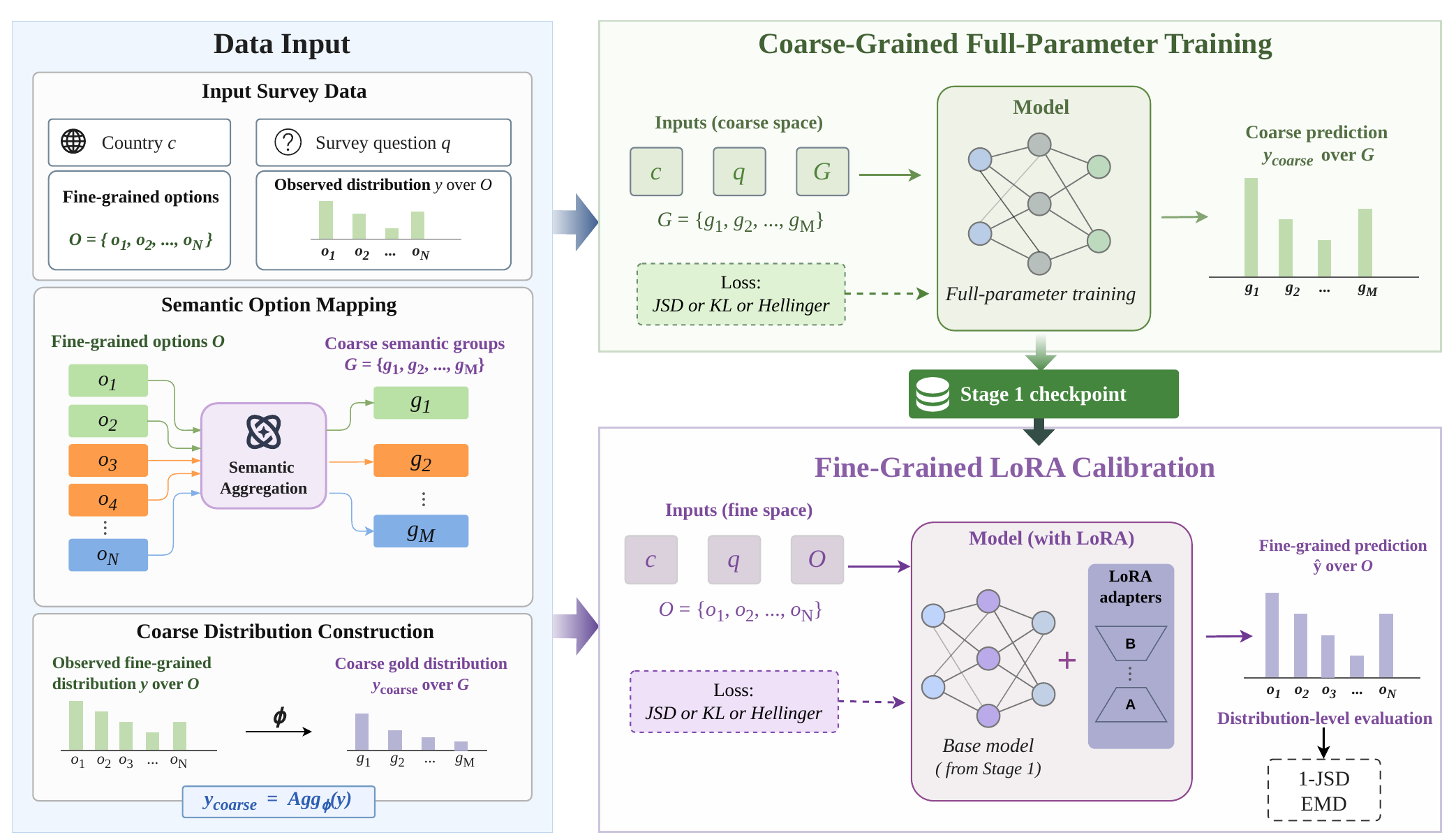}
    \caption{
    Overview of the SemC2F. The method constructs coarse semantic option groups from fine-grained survey options, learns aggregated response distributions through FPT, and then performs LoRA-based fine-grained calibration over the original options.
    }
    \label{fig:framework}
\end{figure}

In this section, we present our Semantic Coarse-to-Fine Framework integrating the semantic structural signal to optimization. As illustrated in Figure~\ref{fig:framework}, the framework comprises three core modules: heterogeneous option aggregation and alignment, aggregated semantic distribution learning, and incremental calibration of fine-grained distributions. Crucially, semantic option mapping bridges the structural preprocessing of heterogeneous options with the subsequent two-stage optimization procedure.

\subsection{Task Formulation}
Given a country or region $c$, a survey question $q$, and $N$ candidate options $O=\{o_1,\ldots,o_N\}$, the task is to predict the option-level response distribution:
\begin{equation}
    \hat{\mathbf{y}} = f(c, q, O), \quad \hat{\mathbf{y}} \in \Delta^{N-1},
\end{equation}
where $\Delta^{N-1}$ denotes the probability simplex over $N$ options. The ground truth $\mathbf{y}$ is obtained by normalizing the observed response frequencies of $c$ in the World Values Survey. This unified objective applies to both the original and the aggregated semantic option spaces, enabling aligned supervision across stages.

\subsection{Heterogeneous Option Aggregation and Alignment}
\label{sec:coarse_mapping}
Survey questions vary considerably in option cardinality and semantic granularity, making direct modeling over raw options challenging. We therefore employ LLM-based adaptive semantic grouping to aggregate semantically similar fine-grained options into coarse-grained categories, providing category-level distributional supervision for the subsequent two-stage training.

Specifically, for a question $q$ with options $O=\{o_1,o_2,\ldots,o_N\}$ ($2 \leq N \leq 11$), we prompt the LLM with the question text and the option texts paired with their identifiers. Leveraging the question context, the LLM identifies the underlying response structure and adaptively determines both category memberships and the number of categories $M$, constrained by $2 \leq M \leq \min(3,N)$. The model outputs a semantic label for each category along with the identifiers of its constituent options, yielding a coarse-grained category set $G=\{g_1,g_2,\ldots,g_M\}$ and an assignment mapping:
\begin{equation}
    \phi: O \rightarrow G.
    \label{eq:mapping_function}
\end{equation}

We require each original option to belong to exactly one non-empty category and verify that the resulting partitions are mutually exclusive and exhaustive. For instances sharing identical question text and option ordering, we reuse the cached mapping to ensure that response distributions across different countries are aggregated under a consistent category partition. These mappings are generated offline during preprocessing and kept frozen throughout training and evaluation; the mapping model and complete prompt specification are provided in \ref{sec:appendix_prompt} and \ref{app:implementation}.

Using the mapping $\phi$, we sum the probabilities of fine-grained options belonging to each category to construct the coarse-grained target distribution $\mathbf{y}^{\mathrm{coarse}} \in \Delta^{M-1}$:
\begin{equation}
    y^{\mathrm{coarse}}_j
    =
    \sum_{i=1}^{N}
    \mathbb{I}\bigl(\phi(o_i)=g_j\bigr)y_i,
    \label{eq:coarse_probability}
\end{equation}
where $j \in \{1, 2, \ldots, M\}$, and $\mathbb{I}(\cdot)$ denotes the indicator function. This aggregation strictly preserves the total probability mass while converting fine-grained supervision into category-level semantic supervision for first-stage training; the original distribution is retained for second-stage incremental calibration. Section~\ref{sec:option_aggregation} further compares alternative grouping strategies and category-count constraints.

\subsection{Two-Stage Optimization Objectives and Loss Formulation}
\label{sec:stage_objectives}

SemC2F uses the semantic mapping $\phi$ to schedule supervision from coarse groups to original options under a unified candidate-scoring architecture. Conditioned on the country-specific prompt and survey question, the model scores each candidate $k \in \{1, \ldots, K\}$ with logit $z_k$ and applies temperature-scaled normalization strictly over valid candidates:
\begin{equation}
    \hat{y}_k
    =
    \frac{\exp(z_k / \tau)}
    {\sum_{j=1}^{K} \exp(z_j / \tau)},
    \quad k = 1, \ldots, K,
    \label{eq:candidate_normalization}
\end{equation}
where $\tau > 0$ is learnable. Because scoring parameters are shared across candidates, switching from $M$ groups to $N$ original options requires no prediction-head modification or reinitialization.

Optimization proceeds across two sequential stages independently of the parameter-update scheme:
\begin{equation}
\begin{aligned}
    \hat{\mathbf{y}}^{\mathrm{coarse}} &= f_{\theta_1}(c, q, G) \in \Delta^{M-1},
    &\mathcal{L}_{\mathrm{coarse}} &= D_1\!\left(\mathbf{y}^{\mathrm{coarse}}, \hat{\mathbf{y}}^{\mathrm{coarse}}\right), \\
    \hat{\mathbf{y}} &= f_{\theta_2}(c, q, O) \in \Delta^{N-1},
    &\mathcal{L}_{\mathrm{fine}} &= D_2\!\left(\mathbf{y}, \hat{\mathbf{y}}\right).
\end{aligned}
\label{eq:stage_objectives}
\end{equation}
In Stage~1, each group $g_j \in G$ concatenates the identifiers and texts of $\{o_i \mid \phi(o_i) = g_j\}$ into a single candidate, supervising group-level probability mass without forcing within-group splits. Initialized from the validation-selected Stage~1 checkpoint, Stage~2 restores the original $N$ options with their identifiers and texts; global normalization over $O$ calibrates within-group distinctions while dynamically adjusting total group mass.

Because coarse alignment and fine calibration exhibit distinct gradient dynamics, we decouple the stage-wise losses over $(D_1, D_2) \in \{\mathrm{JSD}, \mathrm{KL}, \mathrm{Hellinger}\}^2$: symmetric bounded JSD, asymmetric mass-covering forward $\mathrm{KL}(\mathbf{p}\Vert\mathbf{q})$, and symmetric Hellinger distance. All nine pairs are benchmarked in RQ2 (Figure~\ref{fig:loss-combinations}) to identify the optimal objective combination.

\subsection{Stage-Wise Parameter Update Strategies}
\label{sec:update_strategies}

Orthogonal to the divergence losses, two-stage optimization requires choosing which parameters are updated at each stage $s \in \{1, 2\}$. Because Stage~1 builds macro-level semantic structure while Stage~2 calibrates fine-grained option probabilities, using a uniform update scope may either under-adapt coarse representations or overwrite them during refinement.

We consider two update modes, FPT (hereafter Full) and LoRA, formulated uniformly for layer weight $W_\ell$ initialized from $W_\ell^{(s-1)}$ (pretrained weights for $s=1$, or the Stage~1 checkpoint for $s=2$):
\begin{equation}
    W_\ell^{(s)} =
    \begin{cases}
        W_\ell^{(s-1)} + \Delta W_\ell, & U_s = \mathrm{Full}, \\[3pt]
        W_\ell^{(s-1)} + \dfrac{\alpha}{r} B_\ell A_\ell, & U_s = \mathrm{LoRA}.
    \end{cases}
    \label{eq:stage_update}
\end{equation}
Under Full, all backbone weights receive unconstrained updates $\Delta W_\ell$; under LoRA, $W_\ell^{(s-1)}$ remains frozen while trainable rank-$r$ adapters ($A_\ell, B_\ell$) with scaling $\alpha/r$ are injected into attention projection layers (details in \ref{app:implementation}). Across all backbones and modes, the temperature $\tau$ and scoring heads (including auxiliary distribution heads where applicable) remain trainable. As discussed in Related Work, Full provides higher plasticity at a greater risk of overwriting prior structure, whereas LoRA applies constrained updates that better preserve learned representations.

Rather than binding a fixed update scheme upfront, we compare single-stage fine-grained training (Full and LoRA) against two-stage combinations $(U_1, U_2) \in \{\mathrm{Full}, \mathrm{LoRA}\}^2$ in RQ2 (Table~\ref{tab:stage-update-strategies}) to identify the optimal strategy, with Figure~\ref{fig:framework} illustrating one representative combination.

\section{Experiment}

\subsection{Dataset Source}

\begin{table}[t]
\centering
\small
\setlength{\tabcolsep}{6pt}
\renewcommand{\arraystretch}{1.12}
\resizebox{\textwidth}{!}{%
\begin{tabular}{@{}lllr@{}}
\toprule
\textbf{Category} & \textbf{Subset} & \textbf{Description / Configuration} & \textbf{Size} \\
\midrule
\multirow[c]{3}{*}{Countries}
  & $C_1$ & Base country set & 46 countries \\
  & $C_2$ & Africa-focused held-out$^{\mathrm{a}}$ & 8 countries \\
  & $C_3$ & Cross-regional medium-GDP held-out$^{\mathrm{b}}$ & 11 countries \\
\midrule
\multirow[c]{3}{*}{Questions}
  & $Q_1$ & General baseline & 150 items \\
  & $Q_2$ & Religious and ethical values & 35 items \\
  & $Q_3$ & Political interest and culture & 59 items \\
\midrule
\multirow[c]{3}{*}{Splits}
  & Train & $C_1{\times}Q_1$ & 6,841 instances \\
  & Validation & $C_1{\times}Q_2$ & 1,586 instances \\
  & Test & $C_1{\times}Q_3$, $C_2{\times}Q_1$, $C_2{\times}Q_3$, $C_3{\times}Q_1$, $C_3{\times}Q_3$ & 6,673 instances \\
\bottomrule
\end{tabular}%
}
\caption{Summary of country partitions, question groups, and dataset splits derived from WVS Wave~7. $^{\mathrm{a}}$Egypt, Ethiopia, Kenya, Libya, Morocco, Nigeria, Tunisia, and Zimbabwe. $^{\mathrm{b}}$Malaysia, Thailand, Czechia, Greece, Nigeria, Morocco, Peru, Colombia, Mexico, Puerto Rico, and New Zealand.}
\label{tab:dataset-splits}
\end{table}

We adopt the country--question response distributions and benchmark splits from Wave~7 of the World Values Survey (WVS, 2017--2022)\footnote{\url{https://www.worldvaluessurvey.org/WVSDocumentationWV7.jsp}} curated by \citet{cao2025specializing}, and aggregate them into coarse Stage~1 targets via Section~\ref{sec:coarse_mapping}. The splits combine three country subsets ($C_1$--$C_3$) and three question groups ($Q_1$--$Q_3$) into training, validation, and five held-out test configurations (Table~\ref{tab:dataset-splits}).

\subsection{Baselines}

Under identical dataset splits, input serialization, label normalization, and evaluation metrics, we compare SemC2F against six baselines spanning diverse distribution modeling paradigms with pretrained language models:
\begin{enumerate}
    \item \textbf{Zero-shot inference (ZS).}
    ZS predicts distributions directly from prompt context without task-specific parameter updates.
    \item \textbf{Single-stage LoRA tuning (LT).}
    LT applies standard LoRA fine-tuning directly to original fine-grained response distributions.
    \item \textbf{CLR-Ridge.}
    Ridge regression~\citep{hoerl1970ridge} maps frozen option representations to centered log-ratio (CLR) targets~\citep{aitchison1982statistical}.
    \item \textbf{Head-only tuning (HT).}
    Inspired by frozen-feature probing~\citep{kumar2022fine}, HT freezes the backbone and updates only the classification head and temperature parameter.
    \item \textbf{SimLLM.}
    SimLLM predicts option-level response distributions via first-token probability alignment~\citep{cao2025specializing}.
    \item \textbf{CultureLLM.}
    CultureLLM performs culturally calibrated fine-tuning on WVS-aligned survey samples~\citep{li2024culturellm}.
\end{enumerate}

\subsection{Models}
\label{sec:model_selection}

We evaluate five pretrained models from four families: DeBERTa-v3-base\footnote{\url{https://huggingface.co/microsoft/deberta-v3-base}} and DeBERTa-v3-large\footnote{\url{https://huggingface.co/microsoft/deberta-v3-large}} \citep{he2023debertav3}, ModernBERT-base\footnote{\url{https://huggingface.co/answerdotai/ModernBERT-base}} \citep{warner2025smarter}, T5-base\footnote{\url{https://huggingface.co/google-t5/t5-base}} \citep{raffel2020t5}, and Qwen3.5-2B-Base\footnote{\url{https://huggingface.co/Qwen/Qwen3.5-2B-Base}} \citep{qwen2026qwen35}. DeBERTa-v3 and ModernBERT are encoder-only models, whereas T5 is an encoder--decoder model. For Qwen3.5-2B-Base, we use the text decoder of the multimodal base model for survey response prediction. Backbone-specific input formatting, candidate-scoring architectures, and training hyperparameters are detailed in \ref{app:implementation}.

\subsection{Metrics}

We compare predicted and country-level reference distributions using $1-\mathrm{JSD}$ and the Earth Mover's Distance, EMD. Here, $\mathrm{JSD}$ is the Jensen--Shannon distance, the square root of the natural-log Jensen--Shannon divergence~\citep{endres2003new}, while EMD, also called the Wasserstein distance, is the minimum work needed to transform one distribution into the other~\citep{rubner1998metric}. Both range from 0 to 1, with higher $1-\mathrm{JSD}$ and lower EMD indicating greater similarity.

\section{Results}

In this section, we investigate the following three research questions:
\begin{description}
    \item[\textbf{RQ1:}] How much does SemC2F improve over various baselines across model architectures and cross-national generalization settings?
    \item[\textbf{RQ2:}] How do loss combinations and training configurations affect the optimization process and final prediction accuracy?
    \item[\textbf{RQ3:}] How do option-aggregation rules and stage-wise learning rates affect distribution prediction?
\end{description}

\subsection{RQ1: Overall Effectiveness Against Baselines}
Table~\ref{tab:main-results} evaluates whether coarse-to-fine adaptation overcomes the limitations of existing baselines. Every reported result is averaged over three random seeds (42, 500, and 3407); this identical multi-seed averaging protocol is maintained across all subsequent experiments and analyses.

\newcommand{\hlcell}[1]{\cellcolor{gray!14}#1}
\begin{table}[t]
\centering
\scriptsize
\setlength{\tabcolsep}{4pt}
\renewcommand{\arraystretch}{1.10}
\resizebox{\textwidth}{!}{
\begin{tabular}{@{}llcccccc cccccc@{}}
\toprule
\multirow[c]{2}{*}{\textbf{Model}} & \multirow[c]{2}{*}{\textbf{Methods}}
& \multicolumn{6}{c}{\textbf{1-JSD}$\uparrow$}
& \multicolumn{6}{c}{\textbf{EMD}$\downarrow$} \\
\cmidrule(lr){3-8}
\cmidrule(lr){9-14}
&
& \textbf{C1-Q3} & \textbf{C2-Q1} & \textbf{C2-Q3} & \textbf{C3-Q1} & \textbf{C3-Q3} & \textbf{AVG}
& \textbf{C1-Q3} & \textbf{C2-Q1} & \textbf{C2-Q3} & \textbf{C3-Q1} & \textbf{C3-Q3} & \textbf{AVG} \\
\midrule

\multirow[c]{5}{*}{DeBERTa-v3-base}
& CLR-Ridge
& 0.6036 & 0.8240 & 0.6121 & 0.8433 & 0.6080 & 0.6904
& 0.0967 & 0.0819 & 0.1043 & 0.0721 & 0.0945 & 0.0883 \\
& HT
& 0.7252 & 0.7900 & 0.7327 & 0.7903 & 0.7344 & 0.7442
& 0.1063 & 0.1035 & 0.1030 & 0.1016 & 0.0985 & 0.1040 \\
& ZS
& 0.6795 & 0.7287 & 0.6592 & 0.7389 & 0.6792 & 0.6905
& \textbf{0.0721} & 0.0879 & \textbf{0.0749} & 0.0915 & \textbf{0.0696} & 0.0796 \\
& LT
& 0.7372 & 0.8029 & 0.7398 & 0.8166 & 0.7453 & 0.7559
& 0.0908 & 0.0921 & 0.0962 & 0.0809 & 0.0825 & 0.0887 \\
& \hlcell{\textbf{SemC2F}}
& \hlcell{\textbf{0.7452}} & \hlcell{\textbf{0.8742}} & \hlcell{\textbf{0.7551}} & \hlcell{\textbf{0.8828}} & \hlcell{\textbf{0.7512}} & \hlcell{\textbf{0.7857}}
& \hlcell{0.0810} & \hlcell{\textbf{0.0618}} & \hlcell{0.0901} & \hlcell{\textbf{0.0571}} & \hlcell{0.0748} & \hlcell{\textbf{0.0752}} \\

\midrule

\multirow[c]{5}{*}{DeBERTa-v3-large}
& CLR-Ridge
& 0.6012 & \textbf{0.8339} & 0.6207 & \textbf{0.8463} & 0.5967 & 0.6839
& 0.0972 & \textbf{0.0783} & 0.0925 & \textbf{0.0712} & 0.1033 & \textbf{0.0877} \\
& HT
& 0.7341 & 0.7618 & 0.7485 & 0.7505 & 0.7363 & 0.7273
& 0.1379 & 0.1611 & 0.1319 & 0.1597 & 0.1314 & 0.1483 \\
& ZS
& 0.7013 & 0.7275 & 0.7147 & 0.7319 & 0.7108 & 0.7076
& 0.0902 & 0.1086 & \textbf{0.0860} & 0.1048 & 0.0874 & 0.0972 \\
& LT
& 0.7347 & 0.7619 & 0.7473 & 0.7636 & 0.7464 & 0.7391
& 0.1376 & 0.1611 & 0.1318 & 0.1582 & 0.1294 & 0.1452 \\
& \hlcell{\textbf{SemC2F}}
& \hlcell{\textbf{0.7500}} & \hlcell{0.8210} & \hlcell{\textbf{0.7498}} & \hlcell{0.8231} & \hlcell{\textbf{0.7512}} & \hlcell{\textbf{0.7727}}
& \hlcell{\textbf{0.0871}} & \hlcell{0.0935} & \hlcell{0.0931} & \hlcell{0.0848} & \hlcell{\textbf{0.0841}} & \hlcell{0.0894} \\

\midrule

\multirow[c]{5}{*}{ModernBERT-base}
& CLR-Ridge
& 0.6393 & \textbf{0.8230} & 0.6468 & \textbf{0.8380} & 0.6376 & 0.7146
& 0.0787 & \textbf{0.0820} & 0.0819 & \textbf{0.0715} & 0.0767 & \textbf{0.0776} \\
& HT
& \textbf{0.7325} & 0.7612 & \textbf{0.7457} & 0.7619 & \textbf{0.7441} & 0.7376
& 0.1308 & 0.1524 & 0.1252 & 0.1492 & 0.1226 & 0.1378 \\
& ZS
& 0.6970 & 0.6866 & 0.7025 & 0.6842 & 0.7136 & 0.6833
& \textbf{0.0749} & 0.1118 & \textbf{0.0792} & 0.1119 & \textbf{0.0674} & 0.0913 \\
& LT
& 0.7104 & 0.8065 & 0.7142 & 0.8248 & 0.7230 & 0.7456
& 0.1009 & 0.0930 & 0.1021 & 0.0805 & 0.0926 & 0.0957 \\
& \hlcell{\textbf{SemC2F}}
& \hlcell{0.7305} & \hlcell{0.7956} & \hlcell{0.7443} & \hlcell{0.8060} & \hlcell{0.7399} & \hlcell{\textbf{0.7497}}
& \hlcell{0.1058} & \hlcell{0.1033} & \hlcell{0.1038} & \hlcell{0.0996} & \hlcell{0.0966} & \hlcell{0.1041} \\

\midrule

\multirow[c]{7}{*}{Qwen3.5-2B-Base}
& CLR-Ridge
& 0.5860 & 0.8194 & 0.6338 & 0.8344 & 0.5697 & 0.6820
& 0.1271 & 0.0837 & 0.1271 & 0.0753 & 0.1347 & 0.1077 \\
& HT
& 0.6802 & 0.8384 & 0.7082 & 0.8407 & 0.6822 & 0.7439
& \textbf{0.0745} & 0.0737 & \textbf{0.0754} & 0.0696 & 0.0761 & \textbf{0.0750} \\
& ZS
& 0.3564 & 0.5126 & 0.3644 & 0.5241 & 0.3479 & 0.4346
& 0.2061 & 0.1711 & 0.2051 & 0.1788 & 0.2148 & 0.1865 \\
& LT
& 0.7189 & 0.8000 & 0.7263 & 0.8115 & 0.7308 & 0.7445
& 0.0960 & 0.0933 & 0.0948 & 0.0875 & 0.0886 & 0.0954 \\
& CultureLLM
& 0.4863 & 0.4883 & 0.4978 & 0.4534 & 0.4984 & 0.4804
& 0.1672 & 0.1880 & 0.1719 & 0.1952 & 0.1788 & 0.1793 \\
& SimLLM
& 0.7237 & 0.8069 & 0.7321 & 0.8182 & 0.7415 & 0.7643
& 0.0884 & 0.1089 & 0.0855 & 0.0990 & 0.0805 & 0.0937 \\
& \hlcell{\textbf{SemC2F}}
& \hlcell{\textbf{0.7487}} & \hlcell{\textbf{0.8635}} & \hlcell{\textbf{0.7516}} & \hlcell{\textbf{0.8783}} & \hlcell{\textbf{0.7520}} & \hlcell{\textbf{0.7866}}
& \hlcell{0.0799} & \hlcell{\textbf{0.0674}} & \hlcell{0.0876} & \hlcell{\textbf{0.0595}} & \hlcell{\textbf{0.0728}} & \hlcell{0.0762} \\

\midrule

\multirow[c]{5}{*}{T5-base}
& CLR-Ridge
& 0.6638 & \textbf{0.8251} & 0.6642 & \textbf{0.8443} & 0.6555 & 0.7196
& 0.0997 & \textbf{0.0804} & 0.1043 & \textbf{0.0704} & 0.1030 & 0.0930 \\
& HT
& 0.7025 & 0.7733 & 0.6980 & 0.8012 & 0.7097 & 0.7277
& 0.0868 & 0.1057 & 0.0946 & 0.0896 & \textbf{0.0790} & 0.0922 \\
& ZS
& 0.6524 & 0.6492 & 0.6844 & 0.6439 & 0.6578 & 0.6571
& \textbf{0.0836} & 0.0942 & \textbf{0.0819} & 0.0940 & 0.0858 & \textbf{0.0874} \\
& LT
& 0.7346 & 0.7708 & 0.7375 & 0.7866 & 0.7455 & 0.7419
& 0.1005 & 0.1024 & 0.0981 & 0.0991 & 0.0928 & 0.1005 \\
& \hlcell{\textbf{SemC2F}}
& \hlcell{\textbf{0.7360}} & \hlcell{0.7730} & \hlcell{\textbf{0.7425}} & \hlcell{0.7867} & \hlcell{\textbf{0.7470}} & \hlcell{\textbf{0.7432}}
& \hlcell{0.1006} & \hlcell{0.0988} & \hlcell{0.0981} & \hlcell{0.0977} & \hlcell{0.0926} & \hlcell{0.0997} \\

\bottomrule
\end{tabular}
}

\caption[Performance comparison under different generalization scenarios.]{
\textbf{Performance comparison of baseline methods and the proposed method under different generalization scenarios.}
ZS denotes zero-shot inference, LT denotes single-stage LoRA fine-tuning on the original fine-grained distributions, and SemC2F denotes our proposed two-stage coarse-to-fine training method. Country--question labels indicate the evaluation settings. Shaded rows denote SemC2F; bold values mark the best result within each model block (higher 1-JSD and lower EMD).
}
\label{tab:main-results}
\end{table}

\paragraph{SemC2F vs.\ Baselines}
Across all five backbones in Table~\ref{tab:main-results}, SemC2F consistently outperforms prompting, frozen-feature, and single-stage fine-tuning baselines in average 1-JSD (e.g., +0.030 over LT with 15\% lower EMD on DeBERTa-v3-base). Zero-shot prompting (ZS) and CultureLLM lack effective calibration (below 0.49 in 1-JSD on Qwen3.5-2B-Base), while frozen-backbone methods (HT and CLR-Ridge) trade alignment for smooth predictions. Single-stage fine-tuning (LT and SimLLM) improves results, yet flat supervision still trails SemC2F (which exceeds SimLLM by 0.022 in 1-JSD and cuts EMD by 19\%) by conflating broad stances with within-group differences. Overall, \textbf{learning coarse semantics before fine-grained calibration} provides a stronger training signal than flat prediction.

\paragraph{Comparison Across Models}
Our framework generalizes across encoder-only, encoder--decoder, and decoder-only model families, achieving the highest average 1-JSD on all five backbones. Notably, SemC2F enables compact DeBERTa-v3-base (0.7857) to nearly match the much larger Qwen3.5-2B-Base (0.7866), and outperforms LT on DeBERTa-v3-large by 0.034 in 1-JSD with 38\% lower EMD. However, gains over LT narrow sharply on ModernBERT-base (+0.004) and T5-base (+0.001), and EMD improves less consistently than 1-JSD because divergence losses do not penalize option distance. Taken together, SemC2F delivers \textbf{consistent alignment gains across model families and narrows model-scale gaps}, though architectures remain sensitive to a shared training schedule.

\paragraph{Unseen Countries vs.\ Unseen Questions}
Evaluating unseen attributes reveals a sharp contrast between country shifts and question shifts. SemC2F yields its largest gains when transferring familiar questions ($Q_1$) to unseen countries ($C_2$ and $C_3$), reaching 0.8828 in 1-JSD on $C_3 \times Q_1$ for DeBERTa-v3-base (+0.066 over LT, 29\% lower EMD), as Stage~1 stances guide option calibration. By contrast, unseen political questions ($Q_3$) prove much harder: 1-JSD drops to 0.73--0.76 even on seen countries ($C_1 \times Q_3$), with margins over LT shrinking to 0.001--0.030. Thus, SemC2F achieves \textbf{strong cross-country generalization on familiar items, but remains limited on unseen topics} where option grouping cannot supply missing country priors.

\subsection{RQ2: Loss Combinations and Two-Stage Training Configurations}

Using DeBERTa-v3-base as the representative backbone, we examine how stage-wise loss combinations and single-stage versus two-stage training configurations (full fine-tuning vs. LoRA) govern two-stage optimization and shape final fine-grained distribution accuracy. 

\begin{figure}[t]
\centering
\includegraphics[width=\linewidth]{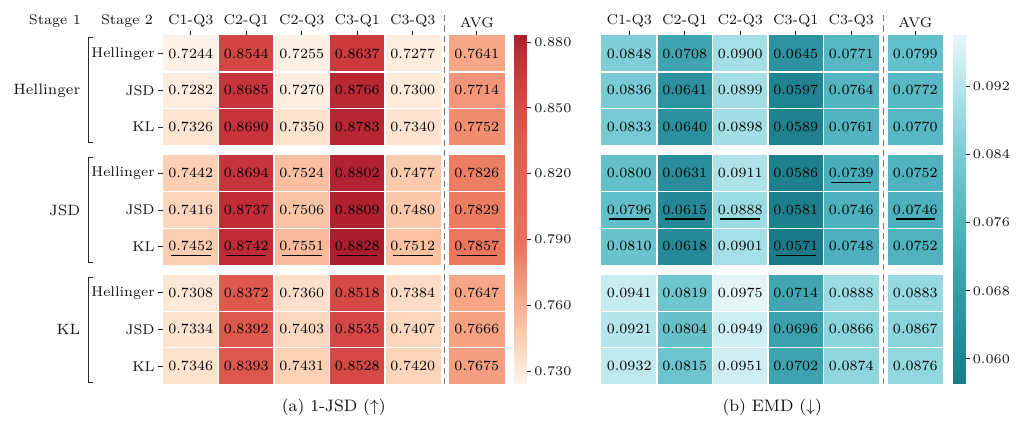}
\caption{Heatmaps of stage-wise loss combinations on DeBERTa-v3-base for (a) 1-JSD ($\uparrow$) and (b) EMD ($\downarrow$). Darker shading indicates better performance, and underlined values mark the best score per column.}
\label{fig:loss-combinations}
\end{figure}

\paragraph{Loss Combinations}
Figure~\ref{fig:loss-combinations} shows that accuracy is governed mainly by the Stage~1 loss (shifting AVG 1-JSD by 0.016--0.019, vs.\ 0.003--0.011 for Stage~2), while Stage~2 acts as fine calibration. In Stage~1, JSD outperforms Hellinger and KL on both metrics by stabilizing coarse learning; by contrast, forward KL over-disperses coarse mass (raising AVG EMD by 16\%--17\% over Stage~1 JSD), whereas Hellinger transfers worse to unseen $Q_3$ topics. Under Stage~1 JSD, Stage~2 variants stay close, with forward KL reaching the highest AVG 1-JSD (0.7857) by recovering minority options and JSD yielding the lowest EMD (0.0746). Thus, \textbf{Stage~1 dominates performance with JSD while Stage~2 calibrates best with KL}, motivating $\mathrm{JSD}\rightarrow\mathrm{KL}$ by default (or $\mathrm{JSD}\rightarrow\mathrm{JSD}$ for EMD).

\begin{table}[!t]
\centering
\small
\setlength{\tabcolsep}{6pt}
\renewcommand{\arraystretch}{1.12}
\begin{tabular}{@{}lcc@{}}
\toprule
\textbf{Method} & \textbf{1-JSD}$\uparrow$ & \textbf{EMD}$\downarrow$ \\
\midrule
Fine Full & 0.7714 & 0.0756 \\
Fine LoRA & 0.7559 & 0.0887 \\
\midrule
Full $\rightarrow$ Full & 0.7689 & 0.0812 \\
Full $\rightarrow$ LoRA & \textbf{0.7857} & \textbf{0.0752} \\
LoRA $\rightarrow$ Full & 0.7792 & 0.0860 \\
LoRA $\rightarrow$ LoRA & 0.7586 & 0.0949 \\
\bottomrule
\end{tabular}
\caption{Training strategies on DeBERTa-v3-base. Fine denotes single-stage fine-grained training; arrows indicate coarse-to-fine training. Full denotes full-parameter fine-tuning. Bold marks the best average test scores.}
\label{tab:stage-update-strategies}
\end{table}

\paragraph{Training Configurations}
\label{sec:stage_update_strategies}
Table~\ref{tab:stage-update-strategies} shows that adding a coarse stage does not automatically help; only \emph{Full$\rightarrow$LoRA} beats the stronger \emph{Fine Full} baseline on both metrics, lifting 1-JSD by 0.014 to 0.7857 with 0.0752 EMD. Specifically, \emph{Full$\rightarrow$Full} drops below \emph{Fine Full} (0.7689 in 1-JSD, 0.0812 in EMD), suggesting that unrestricted Stage~2 updates overwrite coarse Stage~1 structure. Meanwhile, \emph{LoRA$\rightarrow$LoRA} barely improves over \emph{Fine LoRA} and yields the worst EMD (0.0949), while \emph{LoRA$\rightarrow$Full} retains high EMD (0.0860), indicating that LoRA lacks capacity for coarse learning. Thus, effective two-stage training requires \textbf{full-parameter coarse learning paired with constrained LoRA refinement}, making \emph{Full$\rightarrow$LoRA} our default strategy.

\subsection{RQ3: Ablation Study on Option Aggregation and Learning-Rate Sensitivity}

Using DeBERTa-v3-base, we conduct ablation studies to isolate (i) the impact of different semantic option-aggregation rules in constructing coarse targets and (ii) the effect of stage-wise learning-rate configurations on two-stage optimization.

\paragraph{Option Aggregation Strategies}
\label{sec:option_aggregation}
Table~\ref{tab:option-aggregation} compares six strategies for partitioning $N$ original options into $M$ coarse groups. All strategies reuse cached mappings across countries for the same question and compute coarse probabilities via Equation~\ref{eq:coarse_probability}. \emph{Position fixed} groups consecutive options into balanced blocks, with $M=2$ for $N\leq4$ and $M=3$ otherwise; \emph{Random balanced} applies the same rule after a seeded random shuffle (seed $42$). Three \emph{semantic fixed} variants let the LLM group options by meaning under a fixed group count: \emph{m2} uses two groups, \emph{m3} uses three (two for binary items), and \emph{semantic mixed} uses two for $N\in\{2,4\}$ and three otherwise. \emph{Semantic adaptive} lets the LLM choose both $M \in [2, \min(3,N)]$ and group membership from question semantics (Section~\ref{sec:coarse_mapping}; \ref{sec:appendix_prompt}).

Table~\ref{tab:option-aggregation} shows that coarse supervision helps only when option grouping matches question meaning and structure. \emph{Random balanced} drops to 0.7472 in 1-JSD---below single-stage \emph{Fine LoRA} (0.7559 in Table~\ref{tab:stage-update-strategies})---because merging unrelated options creates misleading targets, while \emph{Position fixed} incurs high EMD (0.0853) on non-ordinal items and scales with neutral choices. Even among semantic baselines, fixed group counts cause mismatches (1-JSD 0.7671--0.7781): \emph{m2} forces neutral options into polarized groups, \emph{m3} splits bipolar scales with the worst EMD (0.0893), and \emph{semantic mixed} ignores semantic topology. Overall, \emph{semantic adaptive} achieves the best 1-JSD (0.7857) and EMD (0.0752), showing that \textbf{semantically coherent and adaptive grouping is essential for coarse supervision}, though $M \leq 3$ may compress nominal questions with over three categories.

\begin{table}[t]
\centering
\small
\setlength{\tabcolsep}{4pt}
\begin{tabular}{@{}lcc@{}}
\toprule
Method & 1-JSD $\uparrow$ & EMD $\downarrow$ \\
\midrule
Position fixed & 0.7709 & 0.0853 \\
Random balanced & 0.7472 & 0.0813 \\
Semantic adaptive & \textbf{0.7857} & \textbf{0.0752} \\
Semantic fixed m2 baseline & 0.7671 & 0.0806 \\
Semantic fixed m3 baseline & 0.7781 & 0.0893 \\
Semantic fixed semantic mixed & 0.7695 & 0.0774 \\
\bottomrule
\end{tabular}
\caption{Performance of different option-aggregation strategies with DeBERTa-v3-base.}
\label{tab:option-aggregation}
\end{table}

\begin{figure}[t]
\centering
\includegraphics[width=0.92\linewidth]{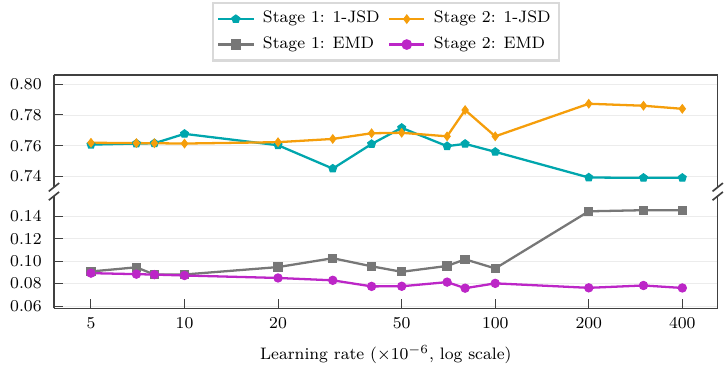}
\caption{Learning-rate sweeps on DeBERTa-v3-base with a broken vertical axis: 1-JSD above and EMD below. Each sweep fixes the other stage's learning rate at $8\times10^{-6}$.}
\label{fig:lr-sensitivity}
\end{figure}

\paragraph{Stage-wise Learning Rates}
Figure~\ref{fig:lr-sensitivity} shows that the two stages exhibit opposite learning-rate trends. Stage~1 peaks mildly at 0.7716 ($5\times10^{-5}$) but collapses to 0.739 at $2\times10^{-4}$ or above (EMD exceeding 0.14); Stage~2 instead rises steadily from 0.762 ($5\times10^{-6}$) to 0.7873 ($2\times10^{-4}$), lowering EMD below 0.08. This contrast reflects parameter scope: full-backbone updates in Stage~1 overwrite pretrained representations under large steps, whereas near-zero-initialized LoRA adapters in Stage~2 need larger steps while the frozen backbone prevents drift. Thus, SemC2F depends on \textbf{a conservative Stage~1 learning rate paired with a larger Stage~2 rate}, and Stage~1's sharp drop above $10^{-4}$ also explains why shared defaults yield smaller gains on ModernBERT-base and T5-base in RQ1.

\section{Discussion}

This study addressed cross-national survey response distribution prediction over heterogeneous option sets, where direct fine-grained training conflates broad attitudinal stances with option-level distinctions. We proposed SemC2F, a two-stage hierarchical adaptation framework that pairs offline LLM-based adaptive semantic option aggregation with full-parameter coarse-grained learning in Stage~1 and LoRA-based fine-grained calibration in Stage~2 under a unified scoring architecture. Across five pretrained backbones and five WVS Wave~7 generalization splits, SemC2F surpassed single-stage LoRA (LT) in 23 of 25 backbone--setting combinations in 1-JSD and ranked highest in average 1-JSD on every backbone (Table~\ref{tab:main-results}). Overall, these findings show that decoupling coarse semantic learning from fine-grained option calibration improves cross-national distribution prediction over direct single-stage fine-tuning across diverse model architectures.

Our experiments also reveal structural and optimization patterns that inform training configuration. Coarse supervision helps only when option groups preserve intrinsic semantics (Table~\ref{tab:option-aggregation}) and parameter updates match stage roles, making \emph{Full$\rightarrow$LoRA} superior to \emph{Full$\rightarrow$Full} and \emph{LoRA$\rightarrow$LoRA} (Table~\ref{tab:stage-update-strategies}). Stage~1 favors bounded JSD and a conservative learning rate (sensitive above $10^{-4}$), whereas Stage~2 benefits from larger LoRA learning rates (Figures~\ref{fig:loss-combinations} and~\ref{fig:lr-sensitivity}). In practice, adaptive \emph{Full$\rightarrow$LoRA} with $\mathrm{JSD}\rightarrow\mathrm{KL}$ and decoupled learning rates is preferred when memory permits, with DeBERTa-v3-base matching Qwen3.5-2B-Base at lower cost. $\mathrm{JSD}\rightarrow\mathrm{JSD}$ or single-stage \emph{Fine Full} suits EMD-oriented or simpler setups; single-stage LoRA or head-only tuning is preferable to \emph{LoRA$\rightarrow$LoRA} under tight memory.

Several limitations suggest directions for future work. First, accuracy remains lower on unseen political questions ($Q_3$, 0.73--0.75 vs.\ up to 0.88 on $Q_1$), since option grouping cannot supply missing country priors; socioeconomic indicators or cross-question retrieval could improve zero-shot topic transfer. Second, offline LLM preprocessing with a static $M \leq 3$ hierarchy may over-compress nominal questions with more categories, motivating end-to-end or multi-level semantic grouping. Third, full-parameter Stage~1 training incurs higher memory cost, is sensitive to the learning rate, and yields uneven gains across backbones (e.g., EMD on T5-base and ModernBERT-base); memory-efficient adaptation such as progressive unfreezing and hybrid divergence--transport objectives may help scale to larger LLMs. Finally, evaluation is limited to country-level WVS Wave~7 aggregates; extensions to demographic subpopulations \citep{suh2025subpop}, other surveys, and multi-wave forecasting remain open.

\section{Conclusion}

This work demonstrates that exploiting the semantic hierarchy of survey answer options improves country-level response distribution prediction.
Through SemC2F, separating broad semantic alignment from option-level refinement yields consistent overall gains across diverse language-model families and cross-national transfer settings, outperforming prompting, frozen-feature, and single-stage fine-tuning baselines.
Moreover, because these improvements hold even on compact encoder backbones, the framework delivers strong accuracy without relying on large-scale generative models.
In practice, SemC2F offers a viable complement to traditional fieldwork for exploratory opinion estimation, especially when extending established survey items to uncovered countries.
Strengthening generalization to novel topics and subnational populations remains the key priority for future work.

\section*{Declaration of AI use}

During the preparation of this manuscript, the authors used AI tools solely for grammar checking and language polishing.
After using these tools, the authors reviewed and edited the content as needed and take full responsibility for the content of the publication.

\section*{Data availability}

The original data used in this study are available
from the World Values Survey Association
\citep{haerpfer2022world}.
The country-level response distributions are derived
from the benchmark released by Cao et al.
\citep{cao2025specializing}.
The implementation code and experimental materials
are available for anonymous review at
\url{https://anonymous.4open.science/r/SemC2F}.

\FloatBarrier

\appendix
\counterwithin*{table}{section}
\counterwithin*{figure}{section}

\section{Coarse-Grained Mapping Prompt}
\label{sec:appendix_prompt}

During data preprocessing, we use DeepSeek to generate adaptive semantic mappings from fine-grained answer options to coarse-grained categories. The LLM receives only the question text and ordered options with their identifiers, without country information or observed response distributions. It selects the number of groups within the range $2 \leq M \leq \min(3,N)$ and returns the response structure, named groups, and a grouping rationale in JSON format. We set the generation temperature to zero and automatically validate the group count, non-empty groups, complete option coverage, and mutually exclusive membership. The mappings are generated during preprocessing and remain fixed during subsequent training and evaluation. Table~\ref{tab:coarse_mapping_prompt} presents the system and user messages used for this procedure.

In the template, \texttt{\{minimum\_groups\}} and \texttt{\{maximum\_groups\}} are set to $2$ and $\min(3,N)$, respectively. The placeholder \texttt{\{question\}} contains the question text, while \texttt{\{options\}} lists the options in their original order, with one option per line in the format \texttt{- <option\_id>: <option\_text>}.

\begin{table}[t]
\centering
\footnotesize
\setlength{\tabcolsep}{8pt}

\begin{tabularx}{\textwidth}{X}
\toprule
\rowcolor{gray!10}
\textbf{System Message} \\
\midrule

\begin{minipage}[t]{\linewidth}
\linespread{1}\fontsize{9}{11}\selectfont\ttfamily\raggedright
Return valid JSON only. Preserve option IDs exactly.
\par
\end{minipage}
\\

\midrule
\rowcolor{gray!10}
\textbf{User Message} \\
\midrule

\begin{minipage}[t]{\linewidth}
\linespread{1}\fontsize{9}{11}\selectfont\ttfamily\raggedright
\setlength{\parindent}{0pt}
\setlength{\parskip}{1.5pt}

You design semantic coarse groups for survey answer options.
\par
Infer the response structure and group options by meaning,
not by country or answer frequency.
\par
Choose the best number of groups from
\{minimum\_groups\} to \{maximum\_groups\}.
\par
Every option ID must occur exactly once. Never invent IDs.
Groups must be non-empty.
\par
Keep response\_structure concise and at most 256 characters.
\par
Return only JSON with this schema:
\par
\begingroup
\setlength{\parskip}{0pt}
\{\par
\hspace*{1.5em}"response\_structure": "...",\par
\hspace*{1.5em}"groups": [\{"name": "...", "option\_ids": ["A"]\}],\par
\hspace*{1.5em}"rationale": "..."\par
\}
\par
\endgroup

\vspace{2pt}
Question:
\par
\{question\}

\vspace{2pt}
Ordered options:
\par
\{options\}

\end{minipage}
\\

\bottomrule
\end{tabularx}
\caption{System and user messages for adaptive semantic option grouping.}
\label{tab:coarse_mapping_prompt}
\end{table}

\section{Implementation Details and Hyperparameters}
\label{app:implementation}

\paragraph{Input formatting and candidate scoring}
In the two-stage experiments, we concatenate the country-specific instruction with the survey question. DeBERTa and ModernBERT encode each question--candidate pair independently, utilizing their native multiple-choice heads. In contrast, T5 and Qwen jointly encode the question alongside all candidates and extract hidden states at the appended candidate-label positions. A shared MLP then scores these hidden states while incorporating the pooled mean representation of all valid candidates. The resulting candidate logits are scaled by a learnable positive temperature and normalized via masked softmax. Coarse-grained candidates are constructed by concatenating the texts of the constituent options within each group, whereas fine-grained candidates retain their original identifiers and texts. Input sequences are capped at 300 tokens, and each model maintains an identical scoring architecture across both stages.

\paragraph{Option mapping implementation}
We implement the option mapping described in Section~\ref{sec:coarse_mapping} using DeepSeek-V4.1-Flash~\citep{deepseekai2026deepseekv41flash}, setting the sampling temperature to 0 and enforcing structured JSON outputs. The complete prompt used for option mapping is provided in \ref{sec:appendix_prompt}.

\paragraph{Training hyperparameters and hardware}
Table~\ref{tab:training-hyperparameters} reports the main hyperparameters used in the two-stage training framework. We omit implementation-specific parameters such as file paths, output directories, logging frequency, checkpoint-saving intervals, and visualization settings. Unless otherwise specified, the same settings are used across models and loss-function combinations. All experiments are conducted on a workstation equipped with eight NVIDIA RTX 4090 GPUs, each with 24 GB memory. The total training cost is estimated by accumulated single-GPU runtime and is approximately 500 GPU hours, excluding data preprocessing and model evaluation.

\begin{table}[t]
\centering
\small
\setlength{\tabcolsep}{6pt}
\renewcommand{\arraystretch}{1.12}
\resizebox{\textwidth}{!}{
\begin{tabular}{lll}
\toprule
\textbf{Hyperparameter} 
& \textbf{Stage 1: coarse-grained FPT} 
& \textbf{Stage 2: fine-grained LoRA training} \\
\midrule
Training objective & Hellinger, JSD, or KL & Hellinger, JSD, or KL \\
Learning rate & $5\times10^{-5}$ & $2\times10^{-4}$ \\
Epochs & 10 & 12 \\
Batch size & 16 & 8 \\
Gradient accumulation steps & 1 & 2 \\
Warmup ratio & 0.12 & 0.10 \\
Weight decay & 0.05 & 0.02 \\
Max gradient norm & 0.8 & 1.0 \\
Max sequence length & 300 & 300 \\
LoRA rank & -- & 16 \\
LoRA alpha & -- & 32 \\
LoRA dropout & -- & 0.1 \\
Selection metric & $1$-JS distance (max.) & $1$-JS distance (max.) \\
Early stopping patience & 5 & 5 \\
Early stopping minimum delta & 0.001 & 0.001 \\
Gradient checkpointing & Enabled & Enabled \\
Dataloader workers & 4 & 4 \\
\bottomrule
\end{tabular}
}
\caption{
Main hyperparameters used in the two-stage training framework. Stage 1 performs FPT on coarse-grained response distributions, whereas Stage 2 performs LoRA-based fine-grained adaptation. Implementation-specific parameters are omitted for clarity.
}
\label{tab:training-hyperparameters}
\end{table}

\FloatBarrier

\bibliographystyle{elsarticle-harv}
\bibliography{references}

\end{document}